\PassOptionsToPackage{numbers,sort}{natbib}
\PassOptionsToPackage{hyphens}{url}
\documentclass[a4paper,fleqn]{cas-dc}

\usepackage{amsmath,amssymb,graphicx,booktabs,tabularx,url,natbib,xcolor,hyperref,orcidlink}
\hypersetup{hypertexnames=false}
\AtBeginDocument{\hypersetup{colorlinks=true,linkcolor=black,citecolor=black,
  urlcolor=black,pdfborder={0 0 0}}}
\ExplSyntaxOn
\RenewDocumentCommand \firstname {} { \textcolor{black}{ \seq_use:Nn \l_stm_au_seq { ~ } } }
\RenewDocumentCommand \surname {}
  { \l_stm_au_sn_seq
    \tl_if_empty:NF \l_stm_au_orcid_tl { \, \exp_args:NV \orcidlink \l_stm_au_orcid_tl } }
\bool_gset_true:N \g_stm_nologo_bool
\RenewDocumentCommand \orcidauthor { m m }
  { \seq_gput_right:Nn \g_stm_orcid_seq
      { \href{https://orcid.org/#1}{ \ttfamily #1 } \parsename{#2} \space(\eadauthor) } }
\ExplSyntaxOff

\graphicspath{{figures/}{figures/output/}{figures/existing/}}

\begin{document}
\let\WriteBookmarks\relax
\def\floatpagepagefraction{1}
\def\textpagefraction{.001}

\shorttitle{TRACE-FRL: utility-guided and privacy-aware coordinated exploration}
\shortauthors{Jany et al.}

\title [mode = title]{TRACE-FRL: Utility-Guided and Privacy-Aware Coordinated Exploration in
Heterogeneous Personalised Federated Reinforcement Learning}

\author[1,2]{Rafsan Jany}[orcid=0000-0001-8346-6938]
\cormark[1]
\ead{rafsanjany@ust.ac.kr}
\author[3]{Muntasir Hossain}[orcid=0009-0004-8479-8343]
\ead{muntasir21@iut-dhaka.edu}
\author[4]{Maisha Rahman}[orcid=0009-0004-6672-1940]
\ead{maisharahman@iut-dhaka.edu}
\affiliation[1]{organization={University of Science and Technology (UST)},
  addressline={Gajeong-ro, Yuseong-gu}, city={Daejeon}, postcode={34113}, country={Republic of Korea}}
\affiliation[2]{organization={Digital Health Research Division, Korea Institute of Oriental Medicine},
  addressline={1672 Yuseong-daero, Yuseong-gu}, city={Daejeon}, postcode={34054}, country={Republic of Korea}}
\affiliation[3]{organization={Department of Computer Science and Engineering, Islamic University of Technology},
  addressline={Board Bazar}, city={Gazipur}, postcode={1704}, country={Bangladesh}}
\affiliation[4]{organization={Department of Electrical and Electronic Engineering, Islamic University of Technology},
  addressline={Board Bazar}, city={Gazipur}, postcode={1704}, country={Bangladesh}}
\cortext[1]{Corresponding author.}

\begin{abstract}
\noindent\textbf{Objective:} Federated offline reinforcement learning must learn from
heterogeneous, decentralised logs without letting behaviour-support constraints push decisions
towards actions with higher learned risk. We introduce TRACE-FRL, a risk-dominant federated
conservative offline reinforcement learning framework, and evaluate it in a glucose-management
case study.

\noindent\textbf{Methods:} Patients acted as federated clients. FedProx-based conservative
Q-learning produced a risk-penalised reference policy (TRACE-Reference). Separate
behaviour-support and one-step risk models fed a pointwise rule (TRACE-Safe) that accepts a
supported alternative only if its frozen-model predicted risk does not exceed that of the
reference action. Models were developed on 60 training, 15 checkpoint and 10 selection MetaboNet
patients and confirmed once on 231 held-out patients (184\,800 transitions) with five matched
fitted Q evaluation (FQE) seeds and a patient-paired hierarchical bootstrap.

\noindent\textbf{Results:} TRACE-Safe exceeded the Behaviour policy by 1.27 FQE units
(95\% CI 0.24 to 2.28) and FedProx-CQL by 1.82 (1.63 to 2.04), and was non-inferior to
TRACE-Reference. Mean predicted unsafe probability fell from 0.102 (Behaviour) to 0.073, a paired
difference of $-0.028$ ($-0.029$ to $-0.028$). The rule raised support alerts in 1.27\% of
transitions, held the reference action in 1.26\% and replaced it in 0.0092\%; the maximum
pointwise risk excess was zero, whereas forced support would have raised predicted risk in
1.26\%. In pre-test stress scenarios it prevented 3986 of 3986 risk-raising forced replacements.
All 13 integrity gates and 8 scientific signals passed.

\noindent\textbf{Conclusions:} Separating behaviour support from learned risk improved offline
estimated value without increasing frozen-model predicted risk. Clinical, external and
cross-domain validation remain necessary.
\end{abstract}


\maketitle

\section{Introduction}\label{sec:intro}

Many treatment decisions are made again and again over time, and their effects show up only
later. Insulin delivery in type~1 diabetes is a clear example: a dose given now changes glucose an
hour from now, and the next decision has to be made before the full effect is known.
Reinforcement learning (RL) is a natural way to describe this kind of problem, because it treats
each decision as part of a sequence and scores it by its delayed consequences
\cite{gottesman2019guidelines,komorowski2018clinician}. In medicine, however, an RL agent cannot
be allowed to learn by trial and error on patients. Learning has to happen offline, from records
of decisions that people already made~\cite{levine2020offline}.

The records themselves are rarely in one place. Glucose and insulin data are produced by
different clinics, device makers, research studies and, in the end, by individual patients. These
holders often cannot or will not pool raw records. Federated learning answers part of this
problem: each client keeps its raw data and sends only model parameters to a server, which
combines them into a shared model~\cite{mcmahan2017fedavg,kairouz2021advances,rieke2020future}.
Combining federated learning with offline RL is attractive, but it brings together two sources of
error that are hard to control at the same time.

The first is distribution shift. A Q-function fitted to a fixed data set can give high values to
actions that were rarely taken in a given state, simply because there is little data to correct
it. A greedy policy then picks exactly those actions~\cite{fujimoto2019bcq,levine2020offline}.
The standard responses keep the learned policy close to the data. Batch-constrained Q-learning
(BCQ) restricts the actions the policy may choose~\cite{fujimoto2019bcq}; conservative
Q-learning (CQL) lowers the values of actions outside the data~\cite{kumar2020cql}; and safe
policy improvement with baseline bootstrapping (SPIBB) falls back to the logged policy where the
data are thin~\cite{laroche2019spibb}. All three treat behaviour support, that is, how often an
action appears in similar states, as a sign that the action can be trusted.

Support, though, is a statement about data coverage, not about outcomes. An action can be common
in the logs and still be linked to worse outcomes in a particular state. In glucose management
this can happen for ordinary reasons: habit, delayed correction, or a cautious dose that leaves
glucose high. If a method forces the policy back to a well-supported action whenever its first
choice is poorly supported, it may move the decision towards an action that the model itself
predicts to be more harmful. We met this problem directly during development. A forced-support
rule that we tested before final evaluation raised the predicted risk of the chosen action in
3986 cases across four stress scenarios. Support and risk need to be modelled as separate things,
and a method needs a clear rule for what to do when they disagree.

The second source of error is client heterogeneity. Patients differ in physiology, devices,
routines and the amount of data they contribute. When local data differ in this way, plain
federated averaging (FedAvg) can drift, and the federated proximal method (FedProx) adds a term
that keeps each local update close to the global model~\cite{li2020fedprox}. Recent work has
studied federated offline RL more directly, including its statistical properties and the effects
of heterogeneous clients and policies~\cite{zhou2024federated,woo2024blessing,xu2026expected}.
Federation keeps raw records local, but it is not a privacy guarantee on its own: shared gradients
and parameters can leak information~\cite{zhu2019deep}, and formal protection needs tools such
as differential privacy or secure aggregation~\cite{abadi2016deep,bonawitz2017practical}.

A last difficulty is evaluation. Without a simulator or a trial, policies are compared with
off-policy evaluation (OPE), most often fitted Q evaluation (FQE)~\cite{le2019batch}. OPE
estimates are sensitive to model choice and coverage, and using the same patients for model
selection and for reporting can make results look better than they are
\cite{tang2021model,voloshin2021empirical}. Claims about a new method are only as strong as the
separation between the data used to build it and the data used to test it.

In this paper we present TRACE-FRL, a federated offline RL framework built around these three
problems. The words in the title have a specific and limited meaning here. The method is
\emph{utility-guided} because every decision is ranked by a learned utility, the conservative
Q-value minus a risk penalty. It is \emph{privacy-aware} because raw transitions stay with each
client during Q-learning, and because we state plainly what this does and does not protect.
\emph{Coordinated exploration} refers to the offline setting, where no new data are collected:
what is explored is the set of actions that the learned policy may choose in place of logged
behaviour, and this search is coordinated by the server through one shared Q-function and by
one common rule that decides when a departure from behaviour is allowed. The setting is
\emph{heterogeneous and personalised} because each patient is a client with their own data and
every decision depends on that patient's current state. We do not fit a separate model for each
patient; heterogeneity is handled through FedProx and through per-patient evaluation.

The main contributions are as follows.
\begin{itemize}
\item A pointwise risk-dominant support rule. It separates behaviour support from learned risk and
keeps the reference action unless a supported alternative has frozen-model predicted risk no
higher than that of the reference action.
\item A federated conservative offline Q-learning scheme for client-partitioned trajectories that
combines FedProx with a CQL penalty weighted by behaviour support.
\item A staged, frozen evaluation protocol with patient-disjoint training, checkpoint, selection
and confirmation sets, five matched FQE seeds and a patient-paired hierarchical bootstrap; the
231-patient confirmation cohort was opened once.
\item An honest separation of evidence: external cohorts whose action and outcome records do not
match the study's decision problem are used only for support audits, not for policy-value
claims.
\end{itemize}

Glucose management is our case study, not the limit of the method. Every component is defined
for generic clients, states, actions, rewards and risk labels. Fig.~\ref{fig:pipeline} gives an
overview of the full pipeline. Section~\ref{sec:related} reviews related work,
Section~\ref{sec:data} describes the data, Section~\ref{sec:methods} gives the method and the
evaluation design, Section~\ref{sec:results} reports the results, and
Section~\ref{sec:discussion} discusses what they do and do not show.

\section{Related work}\label{sec:related}

\subsection{Offline reinforcement learning and conservative value learning}
Offline RL learns a policy from a fixed set of transitions without further interaction
\cite{levine2020offline}. Its main failure mode is extrapolation error: the Bellman target uses
values of actions that the data say little about, and errors in those values build up over
updates~\cite{fujimoto2019bcq}. Three families of methods respond to this. Policy-constraint
methods keep the learned policy close to the behaviour policy, either with a generative model of
logged actions as in batch-constrained Q-learning (BCQ)~\cite{fujimoto2019bcq}, with a
distribution-matching penalty on the support of the data as in BEAR~\cite{kumar2019bear}, or with
a simple behaviour-cloning term added to the actor loss~\cite{fujimoto2021minimalist}.
Value-regularisation methods change the critic instead. Conservative Q-learning (CQL) pushes down
a soft maximum of Q-values while pushing up the values of logged actions, so that the learned
function is a lower bound on the true value in expectation~\cite{kumar2020cql}; implicit
Q-learning avoids querying unseen actions in the target altogether~\cite{kostrikov2022iql}.
Uncertainty-based methods penalise actions on which an ensemble of critics disagrees
\cite{an2021edac,lakshminarayanan2017simple}, and model-based methods such as MOPO and MOReL
penalise rewards or truncate rollouts where a learned dynamics model is unreliable
\cite{yu2020mopo,kidambi2020morel}. All of these methods measure trust through coverage: an
action is safe to choose when the data, or a model fitted to them, say enough about it. Our
federated Q-learning step belongs to the value-regularisation family. It uses a CQL penalty, but
weights it by the behaviour probability of the logged action, so that rare actions are penalised
more strongly.

\subsection{Safe policy improvement, constraints and learned risk}
A second line of work asks for guarantees relative to the policy that produced the data. High
confidence policy improvement returns a new policy only when a lower confidence bound on its
value beats the baseline~\cite{thomas2015high}. Safe policy improvement with baseline
bootstrapping (SPIBB) copies the baseline in state--action pairs that appear fewer than a set
number of times~\cite{laroche2019spibb}. Constrained formulations add an explicit cost signal: a
constrained Markov decision process maximises return subject to a bound on expected cost
\cite{altman1999constrained}, and constrained policy optimisation solves such problems online
with trust-region updates~\cite{achiam2017cpo}. Offline versions of this idea have appeared more
recently. Constraints-penalised Q-learning treats actions that would break the cost constraint
like out-of-distribution actions and lowers their values~\cite{xu2022cpq}, the constrained
decision transformer conditions a sequence model on a target cost~\cite{liu2023cdt}, and a
public benchmark suite now exists for offline safe RL~\cite{liu2024dsrl}. Surveys of safe RL
describe many further ways of adding risk terms or constraints to the objective
\cite{garcia2015safe}. In clinical data, Fatemi et al.~\cite{fatemi2021deadends} learned to
identify treatments that lead towards states from which recovery is unlikely and removed them
from consideration.

These methods share a goal with ours, but they handle support and risk in one of two ways. Some
treat the baseline as the safe default and fall back to it when data are scarce. Others fold
risk into the objective or into a constraint and let the optimiser trade it against value. Neither
says what to do when the well-supported action and the low-risk action are different actions in
the same state. TRACE-FRL keeps the two signals apart and resolves their conflict at each decision:
a supported action is accepted only if it is no worse in learned risk than the action the
risk-penalised policy would have chosen, and otherwise the reference action is kept. SPIBB returns
to the baseline because the data are thin; our rule refuses the baseline when the baseline is
predicted to be riskier.

\subsection{Federated learning, heterogeneity and personalisation}
Federated averaging (FedAvg) trains a shared model by averaging the parameters of locally updated
client models~\cite{mcmahan2017fedavg}. When client data differ, local updates pull in different
directions and the global model can drift. FedProx limits this with a proximal term on the
distance to the global model~\cite{li2020fedprox}, and SCAFFOLD corrects the drift with control
variates~\cite{karimireddy2020scaffold}. Personalised federated learning goes further and gives
each client its own model, for example through meta-learning~\cite{fallah2020perfedavg} or
through a regularised local model that stays close to the global one~\cite{li2021ditto}. In
medicine, federated learning has been used to train models across institutions without moving
patient records, for example for brain tumour segmentation~\cite{sheller2020federated} and for
predicting outcomes of patients with COVID-19 across twenty sites~\cite{dayan2021federated}.
Reviews stress that federation is one part of a privacy design rather than a full answer
\cite{rieke2020future,kairouz2021advances}: shared gradients can be inverted to recover training
data~\cite{zhu2019deep}, and formal protection needs secure aggregation
\cite{bonawitz2017practical} or differential privacy~\cite{abadi2016deep}.

\subsection{Federated reinforcement learning}
Federated RL extends these ideas to agents that share policies or value functions. Early work
studied tolerance to faulty or malicious agents~\cite{fan2021fault} and the effect of
heterogeneous environments on a shared policy~\cite{jin2022federated}. For federated Q-learning,
Woo et al.~\cite{woo2024blessing} showed that heterogeneous clients can give a linear speed-up
rather than only a cost. The offline setting has received attention more recently. Zhou et
al.~\cite{zhou2024federated} gave a statistical treatment of federated offline RL with
heterogeneous sites. FEDORA combines client policies through an ensemble and handles pessimistic
value computation and data heterogeneity across clients~\cite{rengarajan2024fedora}. DRPO
regularises each local update towards both the local behaviour policy and the global aggregated
policy~\cite{yue2024drpo}. FOVA addresses clients whose data differ in quality
\cite{qiao2025fova}, FORLER uses a Q-ensemble with actor rectification~\cite{qiao2026forler}, and
Xu et al.~\cite{xu2026expected} weight client models by both their Q-values and how far their
policies drift from the data. In healthcare, federated RL has been applied to sepsis treatment
\cite{oh2025federated}.

These studies establish that offline RL can be federated, and several of them control
distribution shift at the client level. None of them, to our knowledge, models behaviour support
and outcome risk as separate quantities, and none states what a federated policy should do when
the two disagree. Table~\ref{tab:related} summarises this comparison.

\begin{table*}[pos=!tbp]
\caption{Comparison with closely related methods. A tick means that the property is a stated part
of the method; a dash means that it is not. ``Coverage control'' covers policy constraints,
conservative values, pessimism and behaviour regularisation. ``Learned risk or cost'' means an
explicit risk, cost or dead-end signal separate from the reward. ``Conflict rule'' means an
explicit decision rule for states in which the well-supported action and the low-risk action
differ.}\label{tab:related}
\centering\footnotesize
\begin{tabular*}{\textwidth}{@{\extracolsep{\fill}}llccccc@{}}
\toprule
Method & Family & Offline & Federated & \shortstack{Coverage\\control} & \shortstack{Learned risk\\or cost} & \shortstack{Conflict\\rule} \\
\midrule
BCQ~\cite{fujimoto2019bcq} & Policy constraint & \checkmark & -- & \checkmark & -- & -- \\
CQL~\cite{kumar2020cql} & Conservative value & \checkmark & -- & \checkmark & -- & -- \\
SPIBB~\cite{laroche2019spibb} & Safe improvement & \checkmark & -- & \checkmark & -- & -- \\
CPQ~\cite{xu2022cpq} & Offline constrained RL & \checkmark & -- & \checkmark & \checkmark & -- \\
Medical dead-ends~\cite{fatemi2021deadends} & Risk identification & \checkmark & -- & -- & \checkmark & -- \\
FEDORA~\cite{rengarajan2024fedora} & Federated offline RL & \checkmark & \checkmark & \checkmark & -- & -- \\
DRPO~\cite{yue2024drpo} & Federated offline RL & \checkmark & \checkmark & \checkmark & -- & -- \\
Xu et al.\ \cite{xu2026expected} & Federated offline RL & \checkmark & \checkmark & \checkmark & -- & -- \\
TRACE-FRL (ours) & Federated offline RL & \checkmark & \checkmark & \checkmark & \checkmark & \checkmark \\
\bottomrule
\end{tabular*}
\end{table*}

\subsection{Off-policy evaluation and model selection}
Without a simulator or a trial, policies are compared with off-policy evaluation (OPE). Importance
sampling reweights logged returns by the ratio of target to behaviour action probabilities
\cite{precup2000eligibility}; doubly robust estimators combine these weights with a learned value
model to reduce variance~\cite{jiang2016doubly}; and fitted Q evaluation (FQE) fits the target
policy's Q-function to logged transitions and reads off its value at initial states
\cite{le2019batch}. Large empirical comparisons show that no estimator wins everywhere and that
accuracy depends on function class, coverage and the gap between behaviour and target policies,
with FQE often among the more reliable choices~\cite{voloshin2021empirical,fu2021benchmarks}.
Tang and Wiens~\cite{tang2021model} showed that, in healthcare data, choices about how models are
selected can change which policy looks best, and recommended keeping selection data separate from
reporting data. Gottesman et al.~\cite{gottesman2019guidelines} gave broader guidance for RL in
healthcare, including care with evaluation and with the claims drawn from it. We follow this
guidance by stopping FQE on a checkpoint set, selecting on a separate set, and opening a large
confirmation set only once, with uncertainty that accounts for both patients and evaluator seeds.

\subsection{Reinforcement learning for glucose management}
RL has a long history in diabetes research, reviewed by Tejedor et al.~\cite{tejedor2020rl}; RL
in healthcare more widely is surveyed by Yu et al.~\cite{yu2021rlhealthcare}. Much of the glucose
work trains agents online in the UVA/Padova simulator~\cite{man2014uva}. Fox et
al.~\cite{fox2020deep} trained deep RL controllers for closed-loop glucose control in simulation
and showed that they can adapt to new individuals with little data, and Zhu et
al.~\cite{zhu2021basal} used double Q-learning for basal insulin and glucagon delivery in silico.
Offline methods have followed. Zhu et al.~\cite{zhu2023offline} studied offline deep RL and OPE
for basal insulin control. Emerson et al.~\cite{emerson2023offline} showed that offline methods
such as BCQ and CQL can learn glucose control policies with fewer unsafe events than online
training, and later work by the same group used human feedback to make control more flexible
\cite{emerson2026flexible}. Beolet et al.~\cite{beolet2024endtoend} trained offline RL agents on
real patient data and used OPE for personalisation without a simulator. This body of work shows
that RL, and offline RL in particular, can operate on realistic glucose records. It is mostly
centralised or simulated, and it does not offer a federated mechanism for the support--risk
conflict.

\subsection{Positioning}
Each strand above is well developed. What is missing is their combination in one framework that
can be checked: federated conservative learning across heterogeneous clients, separate models for
support and outcome risk, an explicit rule for resolving conflicts between them at each decision,
and a frozen client-level evaluation that keeps selection and reporting apart. TRACE-FRL is our
attempt to provide that combination. We do not claim the first offline RL method for diabetes,
the first safe offline RL method or the first federated offline RL method.

\section{Case study data}\label{sec:data}

\subsection{Why glucose management}\label{sec:why}
We chose glucose management because it offers what a test of federated offline RL needs
without inventing synthetic clients or arbitrary actions. Continuous glucose monitoring (CGM)
gives a dense state signal, insulin records give actions, and future glucose gives a delayed
outcome. Patients differ in physiology, behaviour, devices and data volume, which gives a natural
non-identically distributed federated setting. Online exploration with insulin is clearly not
acceptable, which is the reason offline and conservative learning matter. Logged actions can be
common and still be linked to poor outcomes, so support and risk can disagree. Finally, several
public cohorts exist, which allows both a large internal confirmation and external audits.

\subsection{Analysis pipeline}\label{sec:pipeline}
\begin{figure*}[pos=!tbp]
  \centering
  \includegraphics[width=\textwidth]{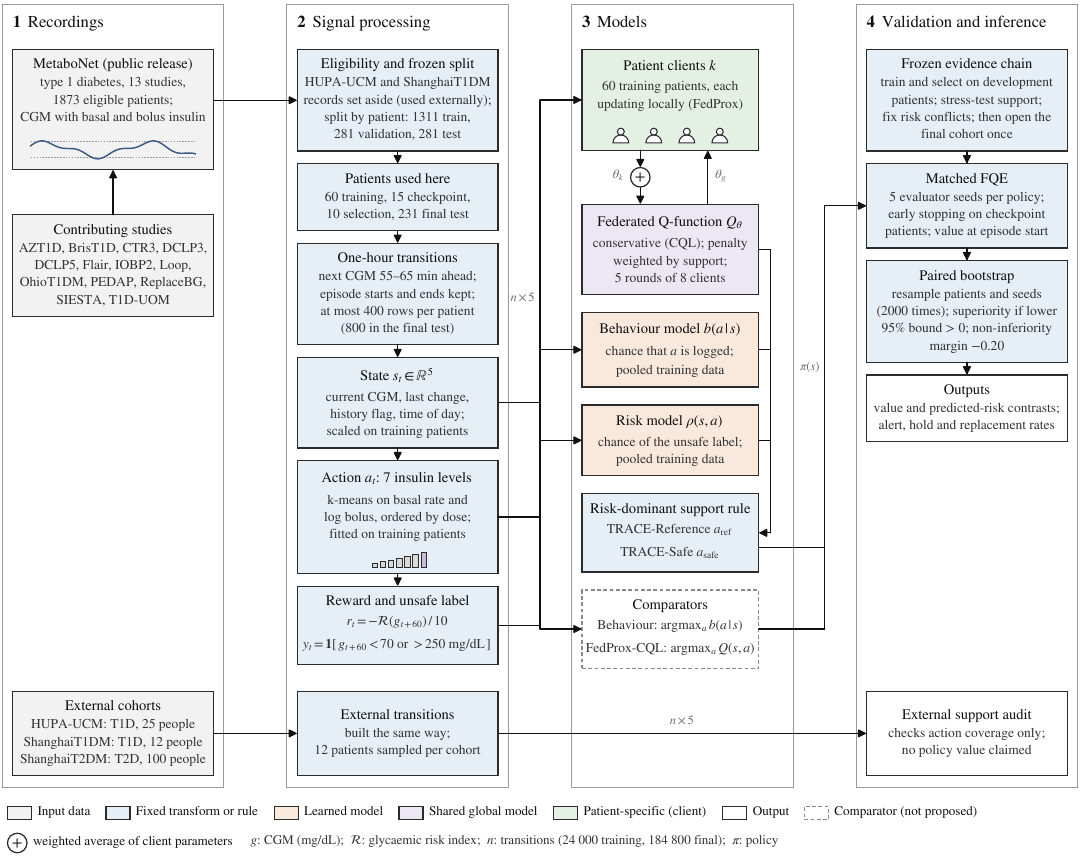}
  \caption{Analysis pipeline. Small traces are schematic, not data.
  (1)~Recordings: the public MetaboNet release (1873 eligible patients from 13 type~1 diabetes
  studies) and three external cohorts used only for support audits.
  (2)~Signal processing: records overlapping the external cohorts are set aside, patients are
  split once into disjoint partitions, and one-hour transitions are built with a five-feature
  state, seven ordered insulin macro-actions, a glycaemic-risk reward and an unsafe label.
  (3)~Models: patient clients train a federated conservative Q-function, behaviour-support and
  risk models are trained on pooled training data, and the risk-dominant support rule gives
  TRACE-Reference and TRACE-Safe; dashed boxes are comparators.
  (4)~Validation and inference: a frozen evidence chain, matched FQE with five seeds and a
  patient-paired hierarchical bootstrap on the 231-patient final cohort, which was accessed once.
  CGM, continuous glucose monitoring; T1D and T2D, type~1 and type~2 diabetes;
  CQL, conservative Q-learning; FedProx, federated proximal optimisation; FQE, fitted Q evaluation;
  $g$, CGM in mg/dL; $\mathcal{R}$, glycaemic risk index; $n$, number of transitions;
  $\pi$, policy.}
  \label{fig:pipeline}
\end{figure*}

Fig.~\ref{fig:pipeline} shows how data move through the study. Recordings come from the public
MetaboNet release and from three external cohorts. Signal processing removes records that
overlap the external cohorts, splits patients once into disjoint partitions and builds one-hour
transitions. The model stage trains a federated Q-function on patient clients, fits behaviour and
risk models, and applies the risk-dominant rule. The validation stage runs matched FQE and the
hierarchical bootstrap on the final cohort, which was opened once after every model, threshold
and endpoint had been fixed.

\subsection{Datasets}\label{sec:datasets}
\textbf{MetaboNet.} MetaboNet is a harmonised type~1 diabetes resource that brings together CGM,
insulin and related records from many studies; it is reported to contain 3135 subjects and 1228
patient-years across its public and restricted parts~\cite{wolff2026metabonet}. We used the
harmonised transition cache available to us, not the full resource. After eligibility checks,
1873 patients from 13 source studies remained, with 130\,257\,236 valid transitions, of which
91\,031\,976 had a valid action record. Thirty-four patients from two source studies were set
aside because those studies are also released as the HUPA-UCM and ShanghaiT1DM cohorts, which we
use for external audits; keeping them out of development avoids patients appearing on both
sides. Five further patients from three sources did not meet the eligibility rules. Four transitions
with implausible insulin values were quarantined rather than clipped.

\textbf{Patient partitions.} The 1873 patients were split once, in a fixed order, into training
(1311), validation (281) and test (281) pools. The analysis then used a small, fixed subset of
these pools (Table~\ref{tab:partitions}). Sixty training patients (65 episodes, 24\,000
transitions) were used to fit state normalisation, action clusters, the behaviour and risk models,
and all Q-functions. Twenty-five validation patients were divided into 15 checkpoint patients,
used only for FQE early stopping and temperature scaling, and 10 selection patients, used for
development decisions. From the test pool, 25 patients had been seen in an earlier development
version and 25 more served as a development confirmation set; both groups were quarantined. The
remaining 231 test patients formed the final confirmation reserve. Transitions were capped
deterministically at 400 per development patient and 800 per confirmation patient, keeping
episode boundaries where possible, which gave 184\,800 final transitions. The caps keep memory
use fixed; they also mean that later parts of long records were not used.
Supplementary Fig.~S1 shows the partitions.

\begin{table}[pos=!htbp]
\caption{Frozen MetaboNet partitions. All partitions are patient-disjoint.}\label{tab:partitions}
\centering\footnotesize
\setlength{\tabcolsep}{3pt}
\begin{tabularx}{\columnwidth}{@{}lrr>{\raggedright\arraybackslash}X@{}}
\toprule
Partition & Patients & Transitions & Use \\
\midrule
Training & 60 & 24\,000 & Models and Q-learning \\
Checkpoint & 15 & 6\,000 & FQE stopping; temperatures \\
Selection & 10 & 4\,000 & Development decisions \\
Quarantined & 50 & -- & Seen in development \\
Final & 231 & 184\,800 & One-time evaluation \\
\bottomrule
\end{tabularx}
\end{table}

\textbf{Transitions.} Each transition links a decision time $t$ to the CGM value about one hour
later, taken from a window of 55 to 65~minutes after $t$. The state has five features: the
current CGM value $g_t$, the change since the previous reading, a flag for whether that history is
available, and the sine and cosine of the hour of day. Features were normalised with training
statistics only. The reward uses the glycaemic risk transform of Kovatchev and colleagues
\cite{kovatchev1997symmetrization,kovatchev2019glycemic}. With glucose $g$ in mg/dL clipped to
$[20,600]$,
\begin{equation}
\begin{split}
f(g)&=1.509\left[(\ln g)^{1.084}-5.381\right],\\
\mathcal{R}(g)&=\min\!\left\{10f(g)^2,\,100\right\},
\end{split}
\end{equation}
and the reward is $r_t=-\mathcal{R}(g_{t+60})/10$, so that values closer to zero are better.
A transition is labelled unsafe, $u_t=1$, if $g_{t+60}<70$ or $g_{t+60}>250$~mg/dL, which match
the thresholds for level~1 hypoglycaemia and level~2 hyperglycaemia in consensus targets for CGM
\cite{battelino2019tir}. The reward is a modelling choice that combines both directions of
glucose risk; it is not a clinical outcome. Episodes end at the last capped transition of a
record, and terminal transitions do not bootstrap.

\textbf{External cohorts.} Three external cohorts were used for audits only. HUPA-UCM contains 25
people with type~1 diabetes and records CGM, insulin, meals, activity, heart rate and sleep
\cite{hidalgo2024hupa}; it gave 309\,367 valid transitions. The ShanghaiT1DM and ShanghaiT2DM
cohorts contain 12 and 100 patients with real-life CGM, diet, medication and clinical
variables~\cite{zhao2023shanghai}; they gave 15\,678 and 112\,342 valid transitions. Their action
records do not match the MetaboNet decision problem closely enough to estimate policy value: the
timing and meaning of insulin records differ, and ShanghaiT2DM describes a different disease.
Earlier development stages confirmed this, because learned transition models did not give
consistent 60-minute action effects in any of the three cohorts. We therefore used them only to
check whether observed actions fall within training support and whether the rule behaves as
intended on new feature rows. No external policy value is reported.

\section{Methods}\label{sec:methods}

\subsection{Problem formulation}\label{sec:formulation}
We consider $K$ clients. Client $k$ holds a data set
$\mathcal{D}_k=\{(s,a,r,s',d,u)\}$ of $n_k$ logged transitions, where $s\in\mathbb{R}^5$ is the
state, $a\in\mathcal{A}=\{0,\dots,6\}$ is one of seven shared actions, $r$ is the reward, $s'$ is
the next state, $d$ marks a terminal transition and $u$ is the unsafe label. Clients share the
action set but not their state distributions or their behaviour. The goal is a single policy
$\pi:\mathcal{S}\to\mathcal{A}$ that scores well on value while not raising learned risk. In the
case study each client is one patient. Nothing in the formulation depends on this choice; a
client could equally be a hospital or a device fleet.

\subsection{Model architecture}\label{sec:architecture}
\begin{figure*}[pos=!tbp]
  \centering
  \includegraphics[width=\textwidth]{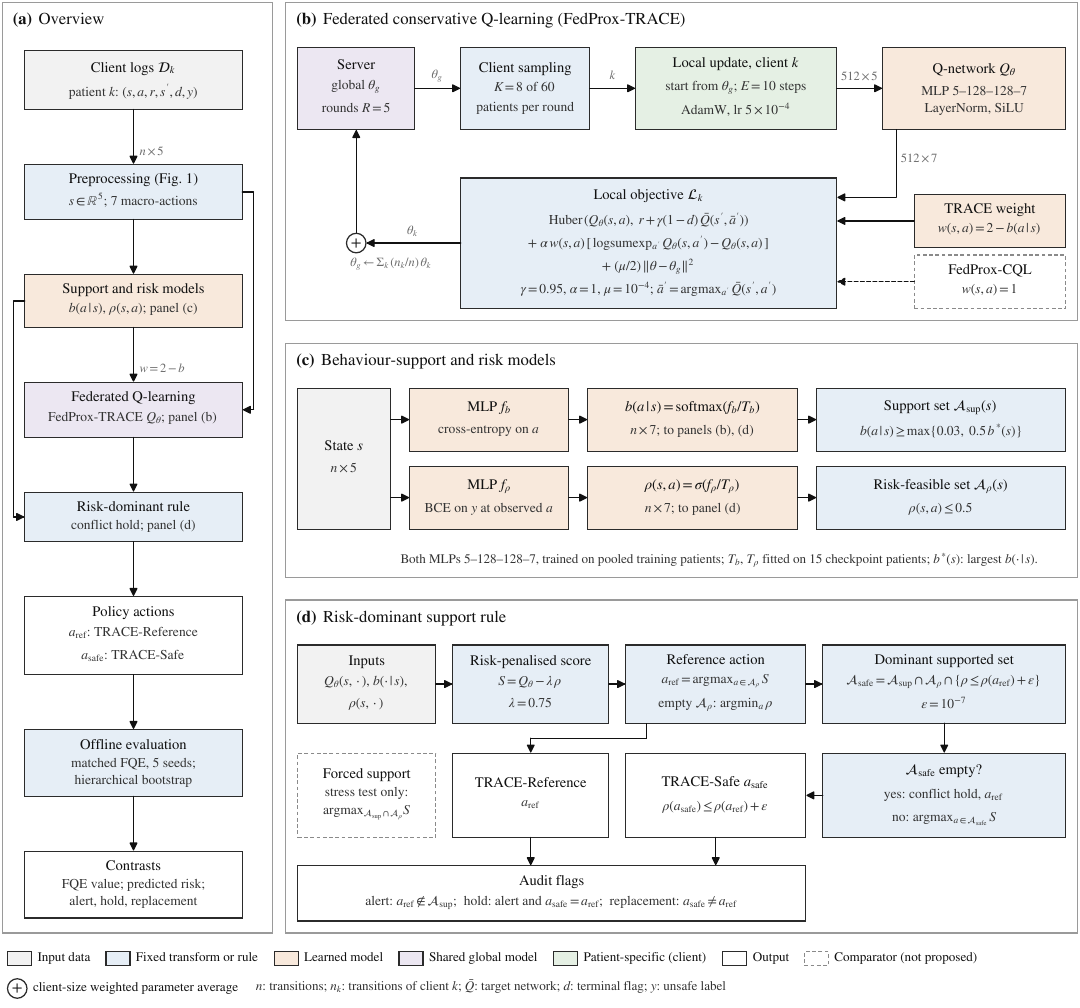}
  \caption{Model architecture. (a)~Overview: client logs are preprocessed, behaviour-support and
  risk models are fitted, the federated Q-function is trained with a support-weighted
  conservative penalty, and the risk-dominant rule returns TRACE-Reference and TRACE-Safe
  actions, which are evaluated offline.
  (b)~Federated conservative Q-learning: in each of $R=5$ rounds the server sends the global
  parameters $\theta_g$ to $K=8$ sampled patient clients; each client takes $E=10$ local steps on
  a Huber temporal-difference loss with a conservative penalty weighted by
  $w(s,a)=2-b(a\,|\,s)$ and a proximal term, and the server averages the client parameters
  $\theta_k$ by data size; FedProx-CQL uses $w(s,a)=1$.
  (c)~Behaviour-support and risk models: two multilayer perceptrons give
  $b(a\,|\,s)$ and $\rho(s,a)$ after temperature scaling, which define the support set
  $\mathcal{A}_{\mathrm{sup}}(s)$ and the risk-feasible set $\mathcal{A}_\rho(s)$.
  (d)~Risk-dominant support rule: the reference action maximises the risk-penalised score
  $S=Q_\theta-\lambda\rho$ over $\mathcal{A}_\rho$; a supported alternative replaces it only if
  its predicted risk is no higher than that of the reference action within $\varepsilon$,
  otherwise the reference action is held. The forced-support variant is a stress-test comparator
  and is not part of TRACE-FRL.}
  \label{fig:architecture}
\end{figure*}

Fig.~\ref{fig:architecture} shows the four parts of TRACE-FRL. Client logs are preprocessed into
transitions (Fig.~\ref{fig:architecture}a). A behaviour model $b(a\,|\,s)$ and a one-step risk
model $\rho(s,a)$ are fitted (Fig.~\ref{fig:architecture}c). A federated Q-function $Q_\theta$ is
trained with a support-weighted conservative penalty (Fig.~\ref{fig:architecture}b). The
risk-dominant rule combines the three into the TRACE-Reference and TRACE-Safe actions
(Fig.~\ref{fig:architecture}d). All networks, including the FQE evaluators, share one design: a
multilayer perceptron with input size 5, two hidden layers of 128 units with layer normalisation
\cite{ba2016layer} and SiLU activations~\cite{elfwing2018silu}, and seven outputs.

\subsection{Action representation}\label{sec:actions}
\begin{figure*}[pos=!tbp]
  \centering
  \includegraphics[width=\textwidth]{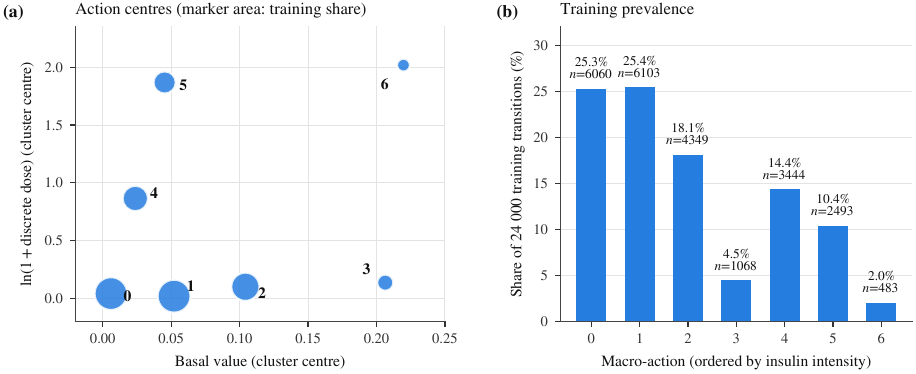}
  \caption{Frozen action representation. (a)~Centres of the seven insulin macro-actions in the
  clustering space (basal value against $\ln(1+\text{discrete dose})$); marker area is
  proportional to the share of training transitions. (b)~Share and count of the 24\,000 training
  transitions in each action, ordered by insulin intensity. The low prevalence of action~6 illustrates the distribution shift
  that motivates conservative learning and behaviour-support auditing. Macro-actions summarise
  heterogeneous insulin delivery and are not individualised clinical doses.}
  \label{fig:actions}
\end{figure*}

Insulin delivery in MetaboNet mixes basal rates and discrete doses recorded in different ways
across studies. We summarised it with seven macro-actions found by $k$-means clustering
\cite{lloyd1982least} on two features computed over the training transitions only: the basal
value and $\ln(1+x)$ of the discrete dose $x$. The clusters were then numbered by insulin
intensity (Fig.~\ref{fig:actions}). Their shares of the training transitions were 25.3\%,
25.4\%, 18.1\%, 4.5\%, 14.4\%, 10.4\% and 2.0\% for actions 0 to 6. The two most intense actions
are rare, which is exactly the setting in which an unconstrained Q-function can overrate an
action. Cluster centres were stored and rebuilt exactly at each later stage; any difference would
have stopped the run. The macro-actions are a summary of logged delivery, not individual doses.

\subsection{Behaviour-support and risk models}\label{sec:aux}
The behaviour model is a seven-way classifier of the logged action given the state, trained with
cross-entropy on pooled training transitions (AdamW, learning rate $10^{-3}$, 450 steps). Its
logits are divided by a temperature $T_b$ chosen on the checkpoint patients from 81 log-spaced
values between 0.1 and 10 to minimise negative log-likelihood~\cite{guo2017calibration}, giving
$b(a\,|\,s)=\mathrm{softmax}(z_b(s)/T_b)_a$. The fitted value was $T_b=1.122$. On checkpoint and
selection patients the model had top-1 accuracy of 0.290 and 0.286 and negative log-likelihood of
1.717 and 1.672, against 1.946 for a uniform guess over seven actions. Behaviour is therefore only
partly predictable from the state, which is what one would expect when the state leaves out
meals and other context.

The risk model has one sigmoid output per action and is trained with binary cross-entropy on the
output of the logged action, using the unsafe label $u$, with the same optimiser settings. Its temperature
$T_\rho$ was chosen in the same way (fitted value 1.0), and $\rho(s,a)=\sigma(z_\rho(s)_a/T_\rho)$ is the predicted probability
that taking action $a$ in state $s$ leads to an unsafe glucose value one hour later. Its area
under the ROC curve was 0.872 on checkpoint patients and 0.888 on selection patients, with Brier
scores of 0.065 and 0.048.

Both models were trained on pooled training data rather than through federation. We note this
because it matters for the privacy reading of the method: in this study only the Q-function was
learned with raw data kept at each client. Training the behaviour and risk models federatively is
straightforward with the same FedProx loop and is part of planned work.

The two models define two action sets for each state. The support set keeps actions whose
behaviour probability passes both an absolute floor and a relative threshold,
\begin{equation}
\begin{split}
\mathcal{A}_{\mathrm{sup}}(s)=\big\{a:\;&b(a\,|\,s)\ge\\
&\max\left(0.03,\;0.5\,b^{*}(s)\right)\big\},
\end{split}
\end{equation}
where $b^{*}(s)$ is the largest value of $b(\cdot\,|\,s)$. The risk-feasible set keeps actions
whose predicted risk is at most one half,
$\mathcal{A}_\rho(s)=\{a:\rho(s,a)\le0.5\}$.

\subsection{Federated conservative Q-learning}\label{sec:fedq}
The Q-function is trained with FedProx over patient clients. In each round the server samples
$K=8$ clients without replacement and sends them the global parameters $\theta_g$. Client $k$
starts from $\theta_g$ and takes $E=10$ steps of AdamW~\cite{loshchilov2019adamw} (learning rate
$5\times10^{-4}$, weight decay $10^{-5}$, batch size 512, gradient norm clipped at 5) on
\begin{equation}
\begin{split}
\mathcal{L}_k(\theta)={}&\mathbb{E}_{\mathcal{D}_k}\big[\ell_{\mathrm{H}}\big(Q_\theta(s,a)-y\big)\big]\\
&+\alpha\,\mathbb{E}_{\mathcal{D}_k}\big[w(s,a)\,c_\theta(s,a)\big]\\
&+\tfrac{\mu}{2}\lVert\theta-\theta_g\rVert^2,
\end{split}
\end{equation}
with the conservative term
\begin{equation}
c_\theta(s,a)=\log\textstyle\sum_{a'}\exp Q_\theta(s,a')-Q_\theta(s,a),
\end{equation}
where $\ell_{\mathrm{H}}$ is the Huber loss, $y=r+\gamma(1-d)\max_{a'}Q_{\bar\theta}(s',a')$ is
the temporal-difference target from a target network $Q_{\bar\theta}$, a frozen copy of the
parameters at the start of each local update~\cite{mnih2015human}, $\gamma=0.95$, $\alpha=1$ and $\mu=10^{-4}$. The second term is the
CQL penalty~\cite{kumar2020cql}. In TRACE-FRL it is weighted by
\begin{equation}
w(s,a)=1+\left(1-b(a\,|\,s)\right)=2-b(a\,|\,s),
\end{equation}
so that logged actions that are unusual in their state receive up to twice the usual penalty.
The server then sets $\theta_g\leftarrow\sum_{k}(n_k/n)\,\theta_k$, where the sum runs over the
sampled clients and $n$ is their total number of transitions. The final models used $R=5$
rounds. These settings come from the development configuration in which the models were frozen;
we did not retrain them for the final run. The comparator FedProx-CQL uses the same loop with
$w(s,a)=1$ and acts greedily on its own Q-function.

\subsection{Risk-dominant support rule}\label{sec:rule}
At decision time the rule combines $Q_\theta$, $b$ and $\rho$ in three steps.

\emph{Reference action.} The risk-penalised score is $S(s,a)=Q_\theta(s,a)-\lambda\rho(s,a)$ with
$\lambda=0.75$. The reference action is
\begin{equation}
a_{\mathrm{ref}}(s)=\mathrm{argmax}_{a\in\mathcal{A}_\rho(s)}\,S(s,a),
\end{equation}
and, if $\mathcal{A}_\rho(s)$ is empty, the action of lowest predicted risk. The policy that always
takes $a_{\mathrm{ref}}$ is TRACE-Reference.

\emph{Dominant set.} The rule then looks for supported actions that are no riskier than the
reference action:
\begin{equation}
\begin{split}
\mathcal{A}_{\mathrm{safe}}(s)={}&\mathcal{A}_{\mathrm{sup}}(s)\cap\mathcal{A}_\rho(s)\\
&\cap\left\{a:\rho(s,a)\le\rho(s,a_{\mathrm{ref}})+\varepsilon\right\},
\end{split}
\end{equation}
with tolerance $\varepsilon=10^{-7}$.

\emph{Decision.} TRACE-Safe takes the best-scoring action in this set, or holds the reference
action if the set is empty:
\begin{equation}
a_{\mathrm{safe}}(s)=
\begin{cases}
\mathrm{argmax}_{a\in\mathcal{A}_{\mathrm{safe}}(s)}\,S(s,a), & \mathcal{A}_{\mathrm{safe}}(s)\neq\emptyset,\\
a_{\mathrm{ref}}(s), & \text{otherwise.}
\end{cases}
\end{equation}

If the reference action is itself supported, it lies in $\mathcal{A}_{\mathrm{safe}}$ and has the
highest score there, so TRACE-Safe returns it unchanged. The rule matters only when the reference
action is poorly supported. We record three events. A \emph{support alert} occurs when
$a_{\mathrm{ref}}\notin\mathcal{A}_{\mathrm{sup}}$. A \emph{safe replacement} occurs when
$a_{\mathrm{safe}}\neq a_{\mathrm{ref}}$. A \emph{conflict hold} is an alert without a
replacement: the reference action was poorly supported, but every supported option was riskier.
By construction $\rho(s,a_{\mathrm{safe}})\le\rho(s,a_{\mathrm{ref}})+\varepsilon$ in every state.
This is a property of the rule under the frozen risk model, not a statement about true clinical
risk.

For comparison we also computed a forced-support variant, which takes the best-scoring action in
$\mathcal{A}_{\mathrm{sup}}\cap\mathcal{A}_\rho$ and, if that set is empty, the lowest-risk
supported action. This was the rule tested before the correction described in
Section~\ref{sec:development}. It is used only as a diagnostic and is not part of TRACE-FRL.

\subsection{Policies compared}\label{sec:policies}
Four policies were prespecified for the final evaluation. \emph{Behaviour} takes the most
probable action under the calibrated behaviour model, which gives a deterministic summary of what
was usually done in each state. \emph{FedProx-CQL} acts greedily on the FedProx-CQL Q-function.
\emph{TRACE-Reference} and \emph{TRACE-Safe} use the TRACE Q-function with the rule above. All
four were fixed before the final cohort was opened.

\subsection{Offline evaluation and inference}\label{sec:evaluation}
\textbf{Fitted Q evaluation.} For each policy $\pi$ and each of five evaluator seeds, an FQE
network was trained on the 24\,000 training transitions with target
$y=r+\gamma(1-d)\,Q_{\bar\phi}(s',\pi(s'))$, Huber loss, AdamW with the settings above and a
target network copied every 50 steps~\cite{le2019batch}. Every 100 steps we computed the
temporal-difference root mean squared error on the checkpoint patients; after at least 300 steps,
training stopped when this error had not improved for five checks in a row, with at most 1000
steps, and the best checkpoint was kept. The final cohort played no part in stopping. A policy's
value for a patient is the mean of $Q^\pi_\phi(s_0,\pi(s_0))$ over that patient's episode-start
states, and the cohort value is the mean over patients. The seeds were 20342128 to 20342132. The
first two were the seeds used in development, so the development values could be checked against
a full rerun.

\textbf{Uncertainty.} Value contrasts used a patient-paired hierarchical bootstrap with 2000
repetitions. Each repetition drew five seeds with replacement and, within each drawn seed,
resampled the 231 patients with replacement, keeping each patient's two policy values paired.
The statistic was the mean over drawn seeds of the mean patient difference, and the 95\%
interval was taken from the 2.5th and 97.5th percentiles. Predicted-risk contrasts do not depend
on FQE seeds, so they used a patient-paired bootstrap with 2000 repetitions over patient means.

\textbf{Endpoints.} Five primary criteria were fixed in advance (Table~\ref{tab:endpoints}).
TRACE-Safe had to show higher FQE value than Behaviour and than FedProx-CQL (lower bound above
zero), non-inferior FQE value against TRACE-Reference (lower bound above $-0.20$), lower
predicted risk than Behaviour (upper bound below zero), and predicted risk no higher than
TRACE-Reference (upper bound at most $\varepsilon$). We also required that recommendations stay
supported, with the share of actions having $b(a\,|\,s)<0.02$ at most 1\%, and that the
support--risk events be reported in full.

\textbf{Frozen evidence chain.} The study ran in stages. One stage trained and selected models
on development patients; the next stress-tested the support mechanism; the next corrected the
support--risk conflict; and only then was the final cohort evaluated once. Each stage checked the
hashes of the files produced by the stage before it. The final run applied 13 integrity gates,
covering for example patient separation, the size of the reserve, exact rebuilding of the action
clusters, frozen risk and support parameters, complete and paired FQE output, reproduction of
development values and the marking of the final cohort as used, and 8 scientific signals that
restate the endpoints. The final cohort cannot be used for further tuning.

\section{Results}\label{sec:results}

\subsection{Development record before final access}\label{sec:development}
The final method was shaped by failures found during development, and we report them because
they explain its design. Learned transition models did not give consistent 60-minute action
effects in any of the three external cohorts, so the external data were limited to audits. In the
main training stage, the models passed all 20 integrity gates but only 6 of 8 scientific
signals: the support gate had no effect on the development confirmation set, and among 18
prespecified configurations the selected one met only the second-tier selection criteria.

The next stage calibrated the support thresholds over a grid of 16 settings and tested them under
six controlled shifts of the selection patients' states: a hypoglycaemic shift (CGM lowered by
80~mg/dL), a hyperglycaemic shift (CGM raised by 120~mg/dL), a reversed trend, removed history,
a 12-hour clock shift and a combination of these. The chosen setting (floor 0.03, relative
threshold 0.5) made the gate active under shift, with a mean effect of 0.1675, but it also raised
the mean predicted risk by 0.0271. That signal failed, and the stage passed 7 of 8 signals. The
cause was the forced-support rule. When the reference action was poorly supported, the rule
moved to a supported action even when that action had higher predicted risk.

The risk-dominant rule of Section~\ref{sec:rule} was written to correct this. On the same stress
scenarios it reproduced all 3986 risk-raising forced replacements, which occurred in four of the
six scenarios, and prevented every one of them; the largest pointwise excess over reference risk
was zero. The hypoglycaemic shift caused support alerts in 94.1\% of states, all of which became
conflict holds. The hyperglycaemic shift caused alerts in 1.15\% of states, of which 0.85\%
were safe replacements and 0.30\% holds. Removed history and the combined shift caused no
alerts. On clean selection data the corrected policy had validation FQE value $-5.9908$ against
$-5.9910$ for TRACE-Reference, and predicted risk 0.0658 against a budget of 0.0857. This stage
passed 14 of 14 gates and 10 of 10 signals, which was the condition for opening the final cohort.

\subsection{Primary value contrasts}\label{sec:value}
Table~\ref{tab:policies} summarises the four policies on the 231 final patients. Both TRACE
policies had higher mean FQE value ($-5.899$) than Behaviour ($-7.167$) and FedProx-CQL
($-7.717$). Their spread across evaluator seeds was also smaller, with standard deviations of
0.478 against 1.166 and 0.602, and their FQE networks reached lower checkpoint error.
Supplementary Fig.~S2 shows FQE convergence and Supplementary Fig.~S3 the final value for each
seed.

\begin{table*}[pos=!tbp]
\caption{Final-cohort summary for the four prespecified policies (231 patients, five FQE seeds).
FQE values are means over seeds; higher is better. Predicted risk and behaviour support are
patient-macro means under the frozen models. Best step and TD RMSE refer to FQE early stopping on
checkpoint patients.}\label{tab:policies}
\centering\small
\begin{tabular*}{\textwidth}{@{\extracolsep{\fill}}lrrrrrr@{}}
\toprule
Policy & FQE value & SD (seeds) & Pred.\ risk & Support & Best step & TD RMSE \\
\midrule
Behaviour & $-7.1667$ & 1.1661 & 0.10178 & 0.27789 & 740 & 1.24404 \\
FedProx-CQL & $-7.7174$ & 0.6022 & 0.07883 & 0.24785 & 900 & 1.33251 \\
TRACE-Reference & $-5.8991$ & 0.4775 & 0.07341 & 0.24626 & 860 & 1.11821 \\
TRACE-Safe & $-5.8990$ & 0.4777 & 0.07341 & 0.24627 & 860 & 1.11818 \\
\bottomrule
\end{tabular*}
\end{table*}

\begin{figure}[pos=!htbp]
  \centering
  \includegraphics[width=\columnwidth]{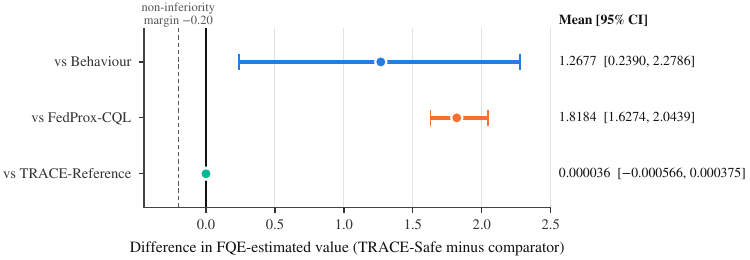}
  \caption{Primary FQE contrasts on the 231-patient final cohort (TRACE-Safe minus comparator).
  Points are mean paired differences and bars are 95\% patient-paired hierarchical bootstrap
  intervals (2000 repetitions over patients and five evaluator seeds); values are printed on the
  right. Both superiority intervals lie above zero, and the interval against TRACE-Reference is
  centred on zero, far above the non-inferiority margin of $-0.20$ (dashed line). Values are FQE
  estimates, not observed outcomes.}
  \label{fig:fqe_contrasts}
\end{figure}

The paired contrasts are shown in Fig.~\ref{fig:fqe_contrasts} and Table~\ref{tab:endpoints}.
TRACE-Safe exceeded Behaviour by 1.2677 FQE units (95\% CI 0.2390 to 2.2786) and FedProx-CQL by
1.8184 (1.6274 to 2.0439). Both lower bounds are above zero, so both superiority criteria were
met. The interval against Behaviour is wider, in line with the larger spread of Behaviour's FQE
estimates across seeds. Against TRACE-Reference the difference was 0.000036 ($-0.000566$ to $0.000375$), well
inside the non-inferiority margin of $-0.20$.

\begin{figure}[pos=!htbp]
  \centering
  \includegraphics[width=\columnwidth]{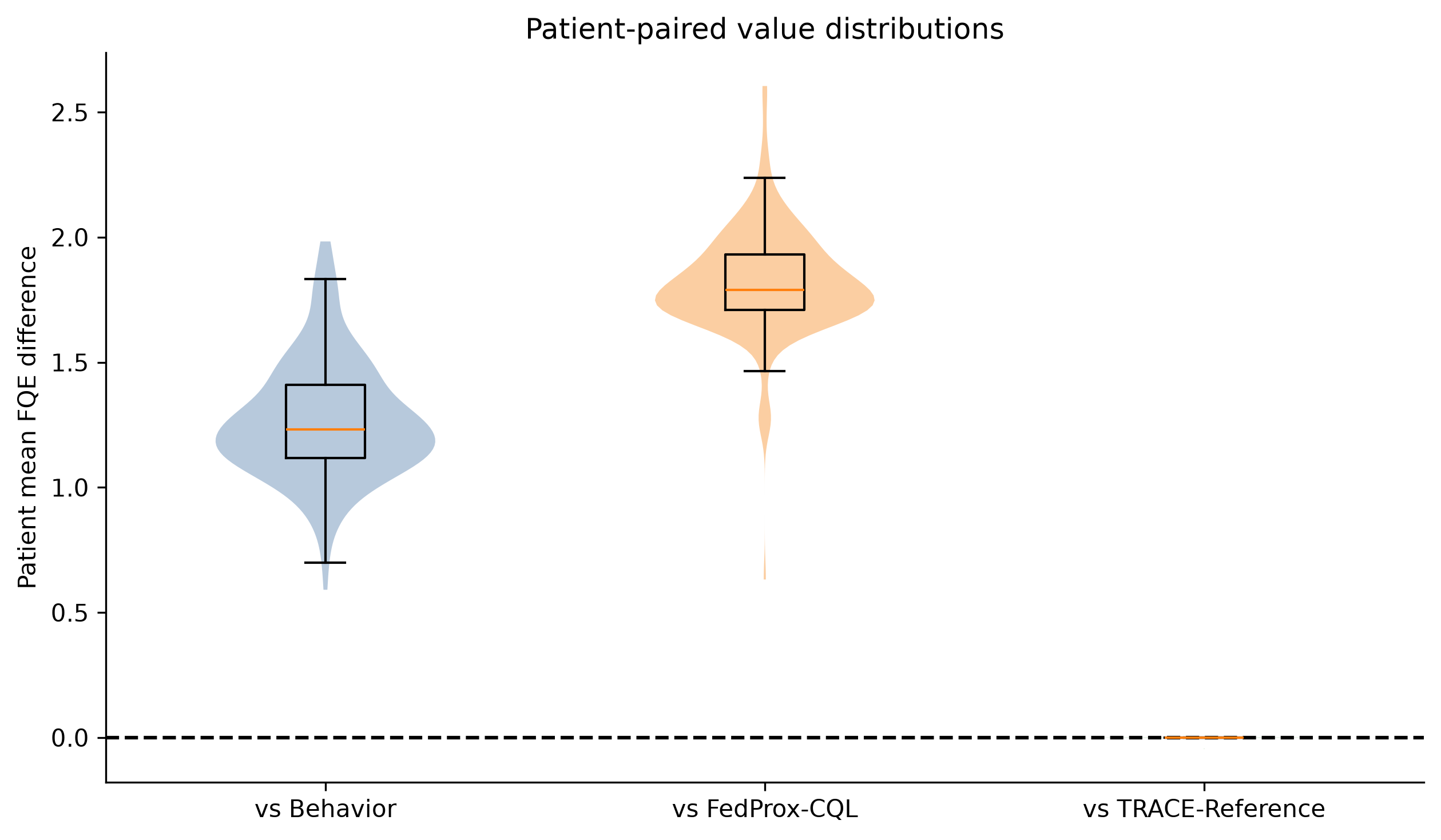}
  \caption{Patient-paired value distributions: patient-mean FQE differences of TRACE-Safe
  against each comparator (violin and box plots; dashed line, no difference). Gains over
  Behaviour and FedProx-CQL are broadly positive across patients and are not driven by a few
  patients, whereas differences against TRACE-Reference are near zero.}
  \label{fig:paired}
\end{figure}

Fig.~\ref{fig:paired} shows the same contrasts at patient level. Differences against Behaviour
and FedProx-CQL are positive for most patients, so the mean gain does not come from a few
patients with large differences. Differences against TRACE-Reference are close to zero for
almost all patients. The value gain therefore comes from the TRACE reference policy, that is,
from the support-weighted federated Q-function and the risk-penalised score, and not from the
support rule.


\begin{table*}[pos=!tbp]
\caption{Primary endpoints for TRACE-Safe on the final cohort. Differences are TRACE-Safe minus
comparator with 95\% bootstrap intervals. All criteria were fixed before final access.}
\label{tab:endpoints}
\centering\small
\begin{tabular*}{\textwidth}{@{\extracolsep{\fill}}llrrc@{}}
\toprule
Endpoint & Comparator & Difference & 95\% CI & Met \\
\midrule
FQE value & Behaviour & 1.2677 & 0.2390, 2.2786 & Yes \\
FQE value & FedProx-CQL & 1.8184 & 1.6274, 2.0439 & Yes \\
FQE value & Reference & 0.000036 & $-0.000566$, 0.000375 & Yes \\
Pred.\ risk & Behaviour & $-0.02837$ & $-0.02905$, $-0.02770$ & Yes \\
Pred.\ risk & FedProx-CQL & $-0.00542$ & $-0.00609$, $-0.00476$ & -- \\
Pred.\ risk & Reference & $-5.4\times10^{-7}$ & $-9.5\times10^{-7}$, $-2.3\times10^{-7}$ & Yes \\
\bottomrule
\end{tabular*}
\par\smallskip
\raggedright\footnotesize Criteria: FQE superiority, lower bound $>0$; non-inferiority, lower
bound $>-0.20$; risk against Behaviour, upper bound $<0$; risk against Reference, upper bound
$\le10^{-7}$. The FedProx-CQL risk contrast was reported but was not a primary criterion.
\end{table*}

\subsection{Frozen-model predicted risk}\label{sec:risk}
\begin{figure*}[pos=!tbp]
  \centering
  \includegraphics[width=\textwidth]{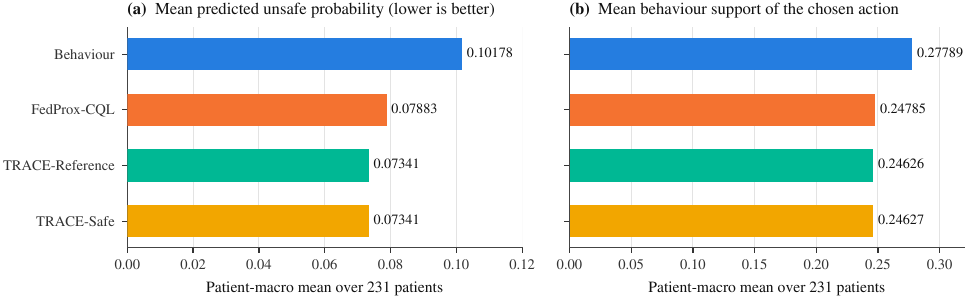}
  \caption{Frozen-model predicted risk (a) and behaviour support of the chosen action (b) for each
  policy on the final cohort. Bars are means of patient-level means over the 231 patients, with
  values printed; uncertainty for the paired differences is shown in Fig.~\ref{fig:risk_contrasts}.
  TRACE policies have lower predicted risk than Behaviour but also lower behaviour support: lower
  learned risk does not coincide with higher support, which is why TRACE-FRL models support and
  risk separately.}
  \label{fig:risk_support}
\end{figure*}

Fig.~\ref{fig:risk_support} compares predicted risk and behaviour support across policies. Mean
predicted unsafe probability was 0.10178 for Behaviour, 0.07883 for FedProx-CQL and 0.07341 for
both TRACE policies. Behaviour support moved the other way: it was highest for Behaviour
(0.27789) and lower for FedProx-CQL (0.24785) and the TRACE policies (0.24626 and 0.24627). The
policies with the lowest learned risk are not the ones that copy the most common action. This is
the tension that TRACE-FRL is built to handle. None of the four policies recommended an action
with $b(a\,|\,s)<0.02$ in any final transition, so the support criterion was met.

\begin{figure}[pos=!htbp]
  \centering
  \includegraphics[width=\columnwidth]{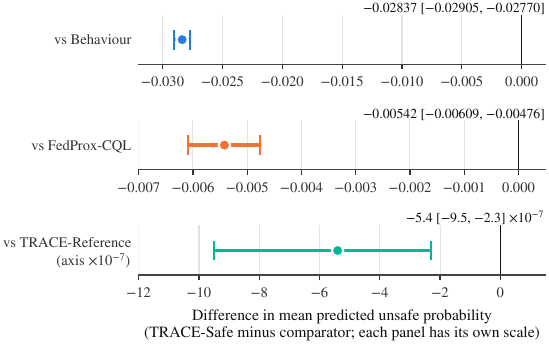}
  \caption{Frozen-model predicted-risk contrasts (TRACE-Safe minus comparator) with 95\%
  patient-paired bootstrap intervals; each row has its own scale, and the last row is in units of
  $10^{-7}$. The intervals against Behaviour and FedProx-CQL lie below zero; the very small
  negative difference against TRACE-Reference confirms non-increase after gating. Outcomes are
  model predictions, not clinical safety events.}
  \label{fig:risk_contrasts}
\end{figure}

The paired risk contrasts are in Fig.~\ref{fig:risk_contrasts}. TRACE-Safe had lower predicted
risk than Behaviour by 0.02837 ($-0.02905$ to $-0.02770$) and lower than FedProx-CQL by 0.00542
($-0.00609$ to $-0.00476$). Against TRACE-Reference the difference was $-5.4\times10^{-7}$
($-9.5\times10^{-7}$ to $-2.3\times10^{-7}$). The rule's few replacements therefore lowered
predicted risk slightly and never raised it. All these quantities are predictions of the frozen
risk model; they are not observed unsafe events.


\subsection{Support--risk mechanism}\label{sec:mechanism}
\begin{figure*}[pos=!tbp]
  \centering
  \includegraphics[width=\textwidth]{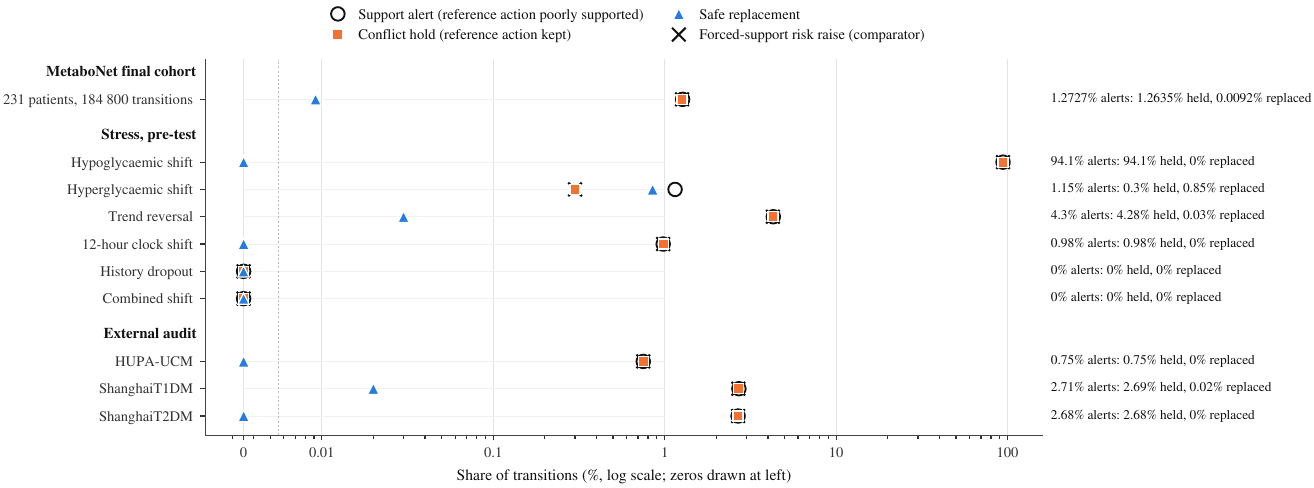}
  \caption{What the risk-dominant rule did, as a share of transitions (log scale; zeros drawn at
  the left). Top: the 231-patient final cohort, where support alerts occurred in 1.2727\% of
  transitions, almost all of them conflict holds (1.2635\%), with 0.0092\% safe replacements.
  Middle: the six controlled stress scenarios applied to the selection patients before final
  access. Bottom: the three external support audits. In every row the forced-support comparator
  would have raised predicted risk exactly where TRACE-Safe held the reference action (crosses
  coincide with squares), and TRACE-Safe never raised it.}
  \label{fig:mechanism}
\end{figure*}

Fig.~\ref{fig:mechanism} breaks down what the rule did across the 184\,800 final transitions. The
reference action was poorly supported in 1.2727\% of transitions. In 1.2635\% the rule held the
reference action because every supported alternative had higher predicted risk, and in 0.0092\%
it replaced the reference action with a supported action that was no riskier. The largest
pointwise excess of TRACE-Safe risk over reference risk was zero. Had the forced-support rule
been used instead, it would have raised predicted risk in 1.2635\% of transitions, that is, in
every case where TRACE-Safe held.

These rates show what the rule is in practice. It is mostly a conflict detector: it finds the
states in which the data and the risk model disagree, and in almost all of them it keeps the
reference action. It rarely adapts the decision. We think this is the right way to describe it,
and we do not claim that it frequently changes recommendations.

\begin{figure}[pos=!htbp]
  \centering
  \includegraphics[width=\columnwidth]{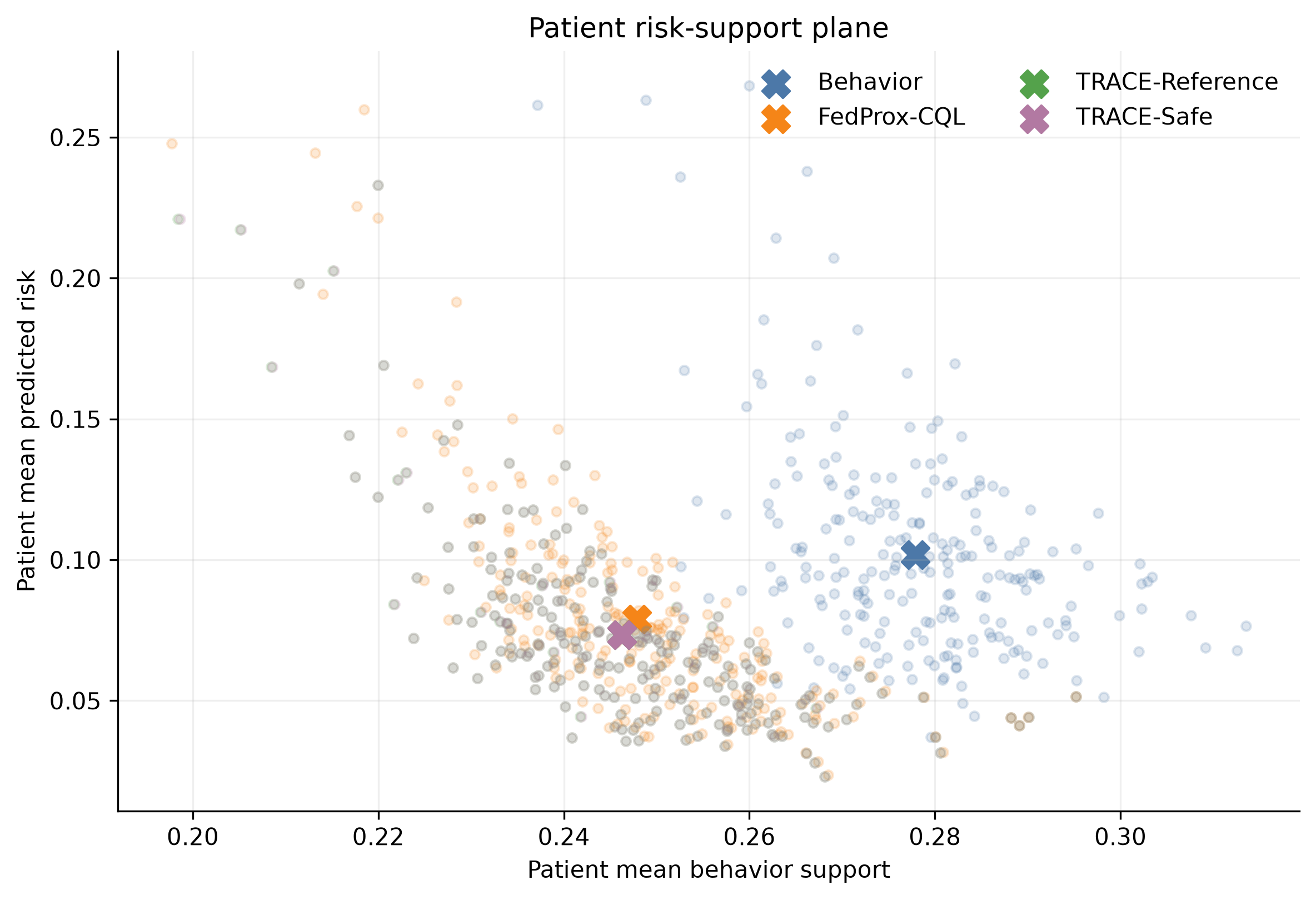}
  \caption{Patient risk--support plane: patient-mean behaviour support against patient-mean
  predicted risk (circles, patients; crosses, policy centroids). Behaviour separates from the
  conservative policies, and patients vary in both support and predicted risk. The TRACE-Safe
  and TRACE-Reference centroids overlap, consistent with rare replacements.}
  \label{fig:plane}
\end{figure}

Fig.~\ref{fig:plane} places each patient by mean behaviour support and mean predicted risk under
each policy. Behaviour sits apart from the conservative policies, with higher support and higher
risk. Patients spread widely along both axes, which shows how heterogeneous the clients are. The
TRACE-Safe and TRACE-Reference centroids overlap, as expected given how rarely they differ.


\subsection{External support audits}\label{sec:external}
The frozen audit sampled 12 patients from each external cohort, about 4800 transitions each. The
share of observed actions that fell inside the training support set was 0.9844 for HUPA-UCM,
0.8704 for ShanghaiT1DM and 0.9258 for ShanghaiT2DM. Support alerts occurred in 0.75\%, 2.71\%
and 2.68\% of transitions (Fig.~\ref{fig:mechanism}, bottom rows). Almost all were conflict
holds, every risk-raising forced replacement
was prevented, no recommendation was unsupported, and the largest pointwise risk excess was zero
in all three cohorts. These results show that the rule behaves as designed on new feature rows.
They do not show that the risk model is calibrated in these cohorts or that the policy has value
there.

\subsection{Protocol integrity}\label{sec:integrity}
\begin{figure*}[pos=!tbp]
  \centering
  \includegraphics[width=\textwidth]{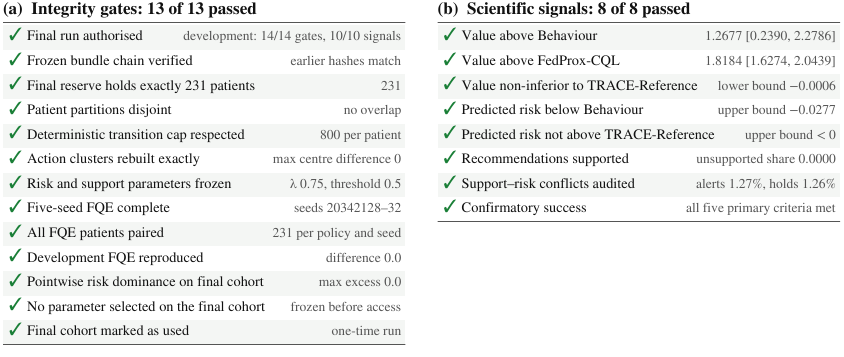}
  \caption{Protocol audit dashboard. All 13 integrity gates (a) and 8 prespecified
  scientific signals (b) passed, with the recorded evidence for each shown on the right, including patient separation, exact action-cluster
  reconstruction, complete matched FQE, development reproduction and final-cohort consumption.
  This is an audit summary, not a performance endpoint.}
  \label{fig:audit}
\end{figure*}

All 13 integrity gates and all 8 scientific signals passed (Fig.~\ref{fig:audit}). The final
reserve held exactly 231 patients with no overlap with any development or quarantined set. Action
centres were rebuilt with a largest difference of zero. The FQE output had 4620 rows, one for
each of 231 patients, five seeds and four policies, with no missing or duplicated pairs. The
full rerun reproduced the development FQE values for the two shared seeds with an absolute
difference of zero. The final cohort was marked as used after this single run.

\section{Discussion}\label{sec:discussion}

\subsection{Main findings}
In a patient-federated glucose case study, the TRACE reference policy had higher FQE-estimated
value and lower frozen-model predicted risk than both the behaviour policy and a FedProx-CQL
comparator, and the risk-dominant rule kept support enforcement from raising predicted risk at
any decision. These results held on 231 patients who played no part in development, under
endpoints and thresholds fixed in advance, with five evaluator seeds and uncertainty that
accounts for both patients and seeds.

It helps to separate the two parts of this result. The value and risk gains belong to the
reference policy. TRACE-Safe and TRACE-Reference differ in fewer than one in ten thousand
decisions, and their mean FQE values differ by less than 0.0001. The rule's contribution is
different: it guarantees, with respect to the frozen risk model, that falling back on support
never makes a decision riskier. That guarantee is not empty. During development the obvious
alternative, forcing the most supported acceptable action, raised predicted risk in 3986 stress
cases, and on the final cohort it would have raised risk in 1.26\% of all decisions.

\subsection{Support is not safety}
The most general lesson concerns the use of behaviour support as a proxy for safety. Policy
constraints, conservative penalties and baseline bootstrapping all lean on the idea that common
actions are safer to take~\cite{fujimoto2019bcq,kumar2020cql,laroche2019spibb}. Our data show a
case where this idea fails in a measurable way. The behaviour policy had the highest support and
the highest predicted risk (Fig.~\ref{fig:risk_support}), and at the level of single decisions
the supported alternative was riskier in nearly every state where the reference action was
poorly supported. This does not mean that support constraints are wrong. It means that support
tells us where the value estimate can be trusted, while a risk model tells us something about
outcomes, and the two should not be merged into one number without a rule for what happens when
they disagree. The hold behaviour of TRACE-Safe is that rule. It differs from SPIBB, which
returns to the baseline because data are scarce~\cite{laroche2019spibb}, and from methods that
remove high-risk treatments without reference to support~\cite{fatemi2021deadends}.

\subsection{Federation, privacy and heterogeneity}
We describe the method as privacy-aware rather than privacy-preserving. In this study the
Q-function was trained with raw transitions kept at each client; only parameters were shared.
The behaviour and risk models, however, were fitted on pooled training data, and no formal
protection was applied to the shared parameters. Model updates can leak information about local
data~\cite{zhu2019deep}, so a real deployment would need secure aggregation
\cite{bonawitz2017practical}, differential privacy~\cite{abadi2016deep}, or both, and would need
to report how much value is lost in exchange. Patients as clients is also a stronger form of
heterogeneity than a few hospitals, since each client holds few transitions. FedProx with a small
proximal coefficient was enough to train a useful shared Q-function in this setting, but we did
not compare it with client-specific fine-tuning or other personalised federated methods.

\subsection{Evaluation discipline}
A large part of the effort in this study went into the evaluation protocol rather than the
model. Keeping checkpoint, selection and confirmation patients apart, freezing every threshold
before final access, using matched seeds and reproducing development numbers exactly do not
remove the bias of FQE, but they close off the most common ways in which offline results are
made to look better than they are~\cite{tang2021model}. The same discipline led us to report the
development failures in Section~\ref{sec:development}. We regard them as part of the evidence:
the final rule exists because an earlier design assumption, that higher support means lower
risk, was tested and found false.

\subsection{Limitations}
The study has clear limits, and the results should be read with them in mind.

\emph{Offline value only.} All value evidence comes from FQE, which can be biased when the
function class is misspecified or coverage is poor~\cite{voloshin2021empirical}. Values are
model-based estimates, not observed returns, and the gains are not causal treatment effects.

\emph{Learned risk.} The risk endpoint is the output of a frozen model with moderate
discrimination. Dominance holds with respect to that model only. We did not test its calibration
outside MetaboNet, and lower predicted risk should not be read as clinical safety.

\emph{Rare replacement.} The rule replaced the reference action in 0.0092\% of final transitions.
The final cohort therefore says little about how well replacements work, as opposed to holds.

\emph{Small training set and development settings.} Sixty training patients is a small number
for a model shared across 231 confirmation patients. The frozen Q-functions were trained with
the shorter development settings (five rounds, eight clients per round, ten local steps).
Larger training cohorts and longer federated training may change the results.

\emph{Caps and macro-actions.} Deterministic caps discard later parts of long records, and the
seven macro-actions compress varied insulin delivery into a few clusters. The policy is not an
individual dosing rule. The state also leaves out meals, activity and other context that matters
for insulin decisions.

\emph{Clients and data.} Patients served as clients, which is not the same as a federation of
hospitals with different devices and protocols. The behaviour and risk models were not trained
federatively. The external cohorts could not support policy-value estimates because their action
records differ from MetaboNet's, so external evidence is limited to support audits.

\emph{One domain.} The formulation is general, but only glucose management has been tested. We
make no claim of performance in other domains.

\subsection{Future work}
Our next steps follow from these limits. First, we will test the same formulation in a second
sequential domain, with clients, states, actions, rewards and risk labels defined and frozen
before evaluation. Second, within glucose management, we will look for an external cohort whose
action timing and outcome records match the decision problem, so that locked policy value can be
estimated outside MetaboNet. Third, we will compare FQE with importance sampling, doubly robust
and model-based estimators to see whether they agree. Fourth, we will check calibration of the
risk model on new cohorts and add an abstention option when the model is uncertain. Fifth, we
will train the behaviour and risk models federatively and add secure aggregation and differential
privacy, with a full report of the cost in value. Sixth, we will design stress cohorts with
enough support--risk conflicts to measure how replacements, not only holds, perform. Simulation
and, much later, staged clinical study under ethical approval would be needed before any claim
about patient benefit.

\section{Conclusions}\label{sec:conclusions}
We presented TRACE-FRL, a federated offline RL framework that combines FedProx with a
support-weighted conservative Q-function, keeps behaviour support and learned risk as separate
signals, and resolves conflicts between them with a pointwise risk-dominance rule. In a
patient-federated glucose case study with 231 held-out patients, the TRACE policies had higher
FQE-estimated value than the behaviour policy and FedProx-CQL, and lower frozen-model predicted
risk. The rule acted rarely, but where it acted it never raised predicted risk, whereas forcing
the supported action would have raised it in 1.26\% of decisions. The broader point is that
data support and outcome risk are different things, and an offline policy should be told
explicitly what to do when they disagree. Federated training of all models, formal privacy,
external policy-value evaluation and a second domain are needed before stronger claims can be
made.

\section*{CRediT authorship contribution statement}
{\raggedright\setlength{\parindent}{0pt}\setlength{\parskip}{3pt}
\textbf{Rafsan Jany:} Supervision, Project administration, Conceptualization, Methodology,
Writing -- review \& editing.\par
\textbf{Muntasir Hossain:} Software, Validation, Formal analysis, Investigation, Data Curation,
Writing -- original draft.\par
\textbf{Maisha Rahman:} Validation, Formal analysis, Investigation, Data Curation,
Writing -- original draft, Visualization.\par}

\section*{Declaration of competing interest}
The authors declare that they have no known competing financial interests or personal
relationships that could have appeared to influence the work reported in this paper.

\section*{Declaration of generative AI and AI-assisted technologies in the manuscript preparation process}
During the preparation of this work the authors used a generative AI assistant to help with
figure code. After using this tool, the authors reviewed and edited the content as
needed and take full responsibility for the content of the published article.

\section*{Funding}
This research did not receive any specific grant from funding agencies in the public,
commercial, or not-for-profit sectors.

\section*{Data availability}
This study used previously published datasets: MetaboNet~\cite{wolff2026metabonet},
the HUPA-UCM diabetes dataset~\cite{hidalgo2024hupa} and the ShanghaiT1DM and ShanghaiT2DM
datasets~\cite{zhao2023shanghai}. Access to these datasets is governed by their original
licences and data use agreements; restricted source records are not redistributed. The analysis
code, frozen configuration, evidence tables and figure scripts will be released at
\url{https://github.com/muntasirhossain2003/TRACE-FRL-Utility-Guided-and-Privacy-Aware-Coordinated-Exploration}.

\bibliographystyle{cas-model2-names}
\bibliography{references}

\end{document}